\pdfoutput=1
\documentclass[5p,times]{elsarticle}
\usepackage[T1]{fontenc}
\usepackage{graphicx}
\usepackage{amssymb}
\usepackage{amsmath}
\usepackage{booktabs}

\usepackage[bookmarks=false]{hyperref}
    \hypersetup{colorlinks,
      linkcolor=blue,
      citecolor=blue,
      urlcolor=blue}

\journal{the 55th SME North American Manufacturing Research Conference (NAMRC 55, 2027)}

\begin{document}
\begin{frontmatter}

\title{What Parameter and Boundary-Operator Revisions Cost a Physics-Informed
Surrogate: Break-Even Reuse in Composite Cure-Cycle Optimization}

\author[a]{Joshua Gibson\corref{cor1}}
\ead{jgibson89@gatech.edu}
\author[b]{Andrew Couch}
\author[c]{Cheng Chen}

\address[a]{Georgia Institute of Technology, Atlanta, GA 30332, USA}
\address[b]{Stanford University, Stanford, CA 94305, USA}
\address[c]{University of Alabama in Huntsville, Huntsville, AL 35899, USA}

\begin{abstract}
Physics-informed neural network (PINN) and physics-informed neural operator
(PINO) surrogates have been developed for cure-cycle optimization of thick
carbon-epoxy aerospace laminates, where each candidate cycle otherwise needs a
finite element method (FEM) solve to check temperature and degree-of-cure
limits. They are cited as up to 500 times faster than FEM, with training cost
amortized over many runs at fixed physics. In autoclave cure the inputs to a
cure model change with prepreg out-time, tooling and the part's position in the
autoclave, and each such revision requires the surrogate to be retrained. This
paper measures how that retraining cost behaves under physics revision and how
the resulting break-even reuse count scales with the cost of one FEM solve. A
PINO trained on twenty FEM solves of a one-dimensional model of the autoclave
cure of a 38~mm AS4/8552 laminate is subjected to five parameter revisions and
one boundary-operator revision, each repaired with ten FEM solves of the
revised problem. In FEM-equivalent solves (FES), wall-clock time divided by
the time of one FEM solve on the same machine, one full FEM optimization costs
31 to 34 FES and one repair 117 to more than 1{,}533 FES. In 22 of 24
revision-strategy pairs the repair succeeds in every seed or in none, and
neither the magnitude of a revision nor how far it moves the solution orders
its cost. On the 0.8~s solve used here the surrogate becomes the cheaper route
after 3.6 to more than 45 re-optimizations per revision; with the cheapest
strategy that count falls to one once a solve costs 7 to 28 times more, and
approaches a floor of 0.59 set
by the twenty FEM solves of training and validation data.
\end{abstract}

\begin{keyword}
physics-informed machine learning \sep neural operators \sep surrogate modeling
\sep composite curing \sep autoclave curing \sep process optimization \sep model
adaptation \sep computational cost
\end{keyword}
\cortext[cor1]{Corresponding author.}

\end{frontmatter}

\section{Introduction}

Cure-cycle optimization of thick carbon-epoxy aerospace laminates searches for
the shortest cycle whose internal exotherm stays within temperature and
degree-of-cure limits, and each candidate cycle requires a finite element method
(FEM) solve. Physics-informed neural network (PINN) and physics-informed neural
operator (PINO) surrogates have been developed to replace those solves
\cite{wurth2023,gao2026,patel2025,humfeld2025}, on the grounds that their
training cost is amortized. While a PINN or PINO surrogate typically costs more to build than FEM in terms of training time, liberal assumptions are made in the literature regarding how effectively this training time is amortized over many production runs. A recent review of physics-informed machine learning (PIML)
across manufacturing processes collects reported speedups from sixteen-fold to
more than four orders of magnitude, including a figure of more
than 500$\times$ for composite cure-cycle optimization \cite{ra2026}.

Revisions to the governing physics equations are commonplace in real manufacturing processes. They arise whenever a material's form is altered, a new system input is incurred, or a boundary treatment is changed. In the autoclave cure of carbon-epoxy laminates, for example, the activation energy of an epoxy prepreg decreases with out-time \cite{vo2012}, and the convective heat-transfer coefficient at a part's surface depends on the part's position in the autoclave \cite{bohne2018}. The review that
collects the speedup figures above identifies the need for PIML that adapts to
changing conditions while preserving prior knowledge, and reports no cost for
doing so \cite{ra2026}. The predominant viewpoint that a surrogate model saves time compared to FEM is justified when the governing physics stay consistent; however, it is unclear
whether the surrogate model will still be faster once the physics are perturbed.

A revision to a physics model can take one of three forms. Parameter
drift changes the value of an existing model parameter, such as an activation
energy, a reaction exponent or a convective heat-transfer coefficient. An
operator change alters a boundary condition or boundary operator. An
equation-form change adds, removes or replaces a governing term or constitutive
mechanism. This paper investigates parameter drift and operator change; no
equation-form change is tested.

This paper measures the cost of a physics revision on a composite cure-cycle
optimization problem. Three research questions are explored. The first is whether
surrogate-driven optimization still costs less than finite-element optimization
once the cost of retraining and validating the surrogate is counted, and how
that answer depends on the cost of one FEM solve. The second
is whether the magnitude of the physics perturbation can predict how quickly the surrogate can be repaired.
The third is whether the cost of retraining the surrogate varies in steps across categories of
physics changes or along a smooth curve.

The testbed is one-dimensional transient conduction through a 38~mm AS4/8552
laminate that is coupled to a two-mechanism cure-kinetics model. The cure cycle is
optimized over peak temperature and hold duration while subject to the following constraints: degree-of-cure, peak-temperature and through-thickness-gradient. The surrogate is a
physics-informed neural operator built for this problem, and it is trained on a physics
residual together with supervised data from twenty FEM solves. Six
revisions are applied, five of them parameter drift and one an
operator change, spanning three levels of solution-field sensitivity, and
results are reported per revision. Each is repaired by four
adaptation strategies: cold start, full fine-tune, last-layer, and low-rank
adaptation (LoRA). Five different seeds are used, giving 120 adaptation runs, and ten
further runs test a second LoRA rank, for 130 in total. Costs on both sides are
reported in FEM-equivalent solves (FES), wall-clock time divided by the median
time of one FEM forward solve, which places GPU training and CPU solves on one
scale.

\section{Related work}

\subsection{Cost components in reported speedups}

Prior work touches on cost comparisons under fixed-physics: W\"urth et al.\
report no training time at all \cite{wurth2023}. Xue et al.\ benchmark an amortized
finite-element surrogate against a discrete-adjoint baseline and state that
their speedup excludes training \cite{xue2020}. Keil et al.\ include offline cost and report 3.89--13.78$\times$
\cite{keil2022}. Sano et al.\ normalize to evaluation count and find
surrogate-assisted optimization slower than pure finite-element analysis at matched budget
\cite{sano2024}. Cui et al.\ itemize data-generation cost inside total training
cost \cite{cui2025}. Fang et al.\ account for surrogate cost inside an iterative
model-development loop rather than a single optimization \cite{fang2025}. De
Hoop et al.\ analyze the cost-accuracy trade-off of operator learning directly,
including the offline sample cost required to reach a given error
\cite{dehoop2022}. Across these papers the number of reuses required to break
even spans more than an order of magnitude when the physics are not being perturbed.

\subsection{Break-even analysis for neural PDE solvers}

Zhang et al.\ normalize the cost of neural partial differential equation (PDE)
solvers into counts of classical forward solves and define
a break-even complexity $N^{*} = B / \max\{C_{\Delta B} - C_{\inf}, 0\}$
\cite{zhang2026}, the same normalization and the same form of break-even used
here. Two distinctions matter. First, Zhang et al.'s error-matching coarsens the classical solver
across a fidelity family until its error matches the surrogate's, where the
present study holds a fixed acceptance criterion against one full-fidelity
configuration. Second, their $B$ is a one-time cost per PDE family: across their
benchmarks no dataset changes equation form, and scaling is explored within
fixed PDE systems. The quantity measured here, $C_{\mathrm{adapt}}$, is paid
again at every revision. Additionally, their classical baseline is a forward solver rather
than an optimization loop, so $C_{\mathrm{FEM,opt}}$ has no counterpart in their
framework.

\subsection{Adaptation under distribution shift}

The nearest benchmark is SIMSHIFT, which holds four industrial FEM and
computational fluid dynamics (CFD) problems with shift
parameterized as severity along one dominant scalar per problem, adaptation by
unsupervised domain adaptation, and an explicit restriction to steady-state
problems \cite{setinek2026}. Winkler and Stoll vary boundary-condition magnitude
on a fixed operator and do not retrain \cite{winkler2026}. Grossmann et al.\
compare PINNs with FEM at fixed physics and identify the offline training phase
as unaccounted in their own discussion \cite{grossmann2024}. Ramezankhani and
Milani report roughly 100$\times$ adaptation speedup on the same application, as
an epoch-count ratio, across task families at fixed equation form
\cite{ramezankhani2024}. None of the four replaces a boundary operator, treats adaptation depth as a design variable, addresses transient
thermochemical processes, or measures cost against an optimization loop. The
questions in Section 1 and the design in Section 3 address those gaps.

\subsection{Warm-starting under parameter drift}

Warm-starting reduces the cost of adapting to parameter drift, a result
confirmed independently in four domains. These domains are as follows: composite curing, where transfer learning under a conductivity
perturbation cuts training time 53--56$\times$ \cite{aminiNiaki2021}; solid
mechanics, where warm-starting across a shear-modulus sweep cuts convergence by
more than an order of magnitude \cite{haghighat2021}; lid-driven-cavity flow,
where it gives roughly 3$\times$ \cite{wong2021}; and nanophotonic device design,
where physics-based transfer learning reduces the training set required for a
new device configuration \cite{kim2025}. This study therefore compares
adaptation strategies of different depth (Section 3.5) instead of simply testing
whether warm-starting helps.
Two papers identify equation-form drift as untested in their own conclusions
\cite{aminiNiaki2021,jeong2024}. Wang et al.\ supply the strategy taxonomy used
in Section 3.5, together with the finding that for PINNs built from multilayer
perceptrons (MLPs), last-layer
fine-tuning underperforms \cite{wangY2025}.

\section{Methodology}

\subsection{Testbed and reference solver}

The testbed is one-dimensional transient conduction through the thickness of an
AS4/8552 carbon-epoxy laminate, which is then coupled to a cure-kinetics rate equation, with
the heat transfer at the laminate surfaces governed by the autoclave air temperature. Consolidation
under autoclave pressure is not modeled. Writing $T$ for
temperature and $\alpha$ for degree of cure,
\begin{equation}
\rho c_p \frac{\partial T}{\partial t}
= \frac{\partial}{\partial x}\!\left(k \frac{\partial T}{\partial x}\right)
+ \nu_r \rho_r H_r \frac{\partial \alpha}{\partial t}
\label{eq:heat}
\end{equation}
with the volumetric heat capacity and heat of reaction formed from constituent
properties at a fiber volume fraction of 0.574. Fiber and resin properties are
taken from Amini Niaki et al.\ \cite{aminiNiaki2021}. The heat of reaction,
600~kJ per kg of resin, and the full kinetics parameter set come from the
Convergent Manufacturing Technologies (CMT) HexPly 8552 materials database
\cite{vanEe2009} and the National Institute for Aviation Research (NIAR)
characterization report \cite{shahkarami2009}, which carry an identical forty-six-parameter table
and serve as two independent primary sources. Through-thickness conductivity is
formed from the temperature-dependent resin conductivity by the mixing rule of
\cite{aminiNiaki2021}.

The cure kinetics are the CMT ``COMPRO Model 15'' form, in which a
diffusion-limited rate $k_D$, tied to the instantaneous glass-transition
temperature through a DiBenedetto model, caps the sum $k_R = k_1 + k_2$ of two
parallel Arrhenius mechanisms through a harmonic mean,
$d\alpha/dt = (1/k_R + 1/k_D)^{-1}$, with
\begin{equation}
\begin{aligned}
k_1 &= A_1 e^{-E_1/RT}(1-\alpha)^{L_1}(\alpha + B_1)^{N_1},\\
k_2 &= A_2 e^{-E_2/RT}(1-\alpha)^{L_2}\alpha^{N_2}.
\end{aligned}
\label{eq:kin}
\end{equation}

Equation \eqref{eq:kin} locates the two perturbed kinetics parameters, and the
locations differ in kind. $E_1$ sits inside an Arrhenius exponential, so scaling
it rescales $k_1$ by $e^{\Delta E_1/RT}$ at every temperature the cycle visits.
$N_1$ is an exponent on $(\alpha + B_1)$, a factor bounded away from zero by
$B_1 = 0.159$, so scaling it reweights $k_1$ along the $\alpha$ axis and leaves
its temperature dependence unchanged. Since $k_R$ is a sum and $k_D$ becomes
active only as vitrification approaches, the two mechanisms are dominant in
different parts of the cycle, and neither perturbation acts uniformly across the
cure. Section 4.4 reports the consequence for adaptation cost.

Equation \eqref{eq:heat} is integrated with backward-Euler conduction and an
explicit reaction source. Diffusion forces a small timestep at this thickness, so treating only the conduction term implicitly removes the binding
stability constraint while leaving the source term cheap to evaluate. The
resulting tridiagonal system is solved by the Thomas algorithm on 41 nodes with
a 6~s timestep. Both faces carry Robin convective boundary conditions,
$-k\,\partial_x T = h\,(T - T_a(t))$ at $x \in \{0, L\}$, with
$h = 45$~W\,m$^{-2}$\,K$^{-1}$.

The tool-side boundary is perturbed in Section 3.4, and the perturbation applies
to the discretized boundary row rather than to a coefficient within it. Writing
$\mathcal{R}$ for the half-control-volume row assembled from the Robin
condition and $\mathcal{D}$ for the Dirichlet row $T_0^{n+1} = T_a$, the
tool face is solved with
\begin{equation}
(1-d)\,\mathcal{R} + d\,\mathcal{D}, \qquad d \in [0,1].
\label{eq:blend}
\end{equation}
At $d = 0$ this is the baseline flux condition. At $d = 1$ the flux condition is
absent and a value condition replaces it, the perfect-tool-contact limit. The
interpolation runs over which of two mathematical statements the row enforces,
and $h$ retains its value throughout. This is the sense in which the revision is
boundary-tier and not coefficient-tier.

\begin{figure*}[t]
\centering
\includegraphics{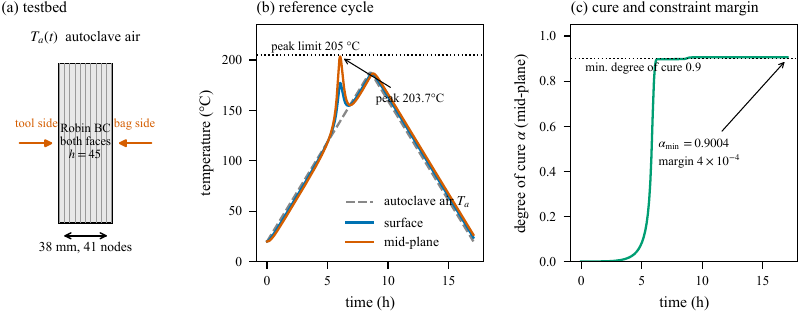}
\caption{Testbed and reference cure cycle. (a) One-dimensional 38~mm laminate,
41 nodes, Robin convective boundary conditions on both faces. (b) Autoclave air-temperature schedule
with the resulting surface and mid-plane temperature; the internal exotherm
raises the mid-plane to 203.7\,$^{\circ}$C against a 205\,$^{\circ}$C limit.
(c) Mid-plane degree of cure. Both process constraints are active at the
reference cycle, the degree-of-cure constraint with a margin of
$4.2\times10^{-4}$.}\label{fig:testbed}
\end{figure*}

The cure-cycle optimization is then, over peak cure temperature
$T_{\mathrm{pk}}$ and hold duration $t_{\mathrm{h}}$,
\begin{equation}
\begin{aligned}
\min_{(T_{\mathrm{pk}},\,t_{\mathrm{h}})} \;&
t_{\mathrm{cyc}} = \frac{2\,(T_{\mathrm{pk}} - T_0)}{\dot r} + t_{\mathrm{h}}\\
\text{s.t.}\;\; & \min_{x} \alpha(x, t_{\mathrm{end}}) \ge 0.9, \\
& \max_{x,t} T(x,t) \le 205\,^{\circ}\mathrm{C}, \\
& \max_{x,t} |\partial_x T| \le 9000\,^{\circ}\mathrm{C\,m^{-1}},
\end{aligned}
\label{eq:opt}
\end{equation}
over the design box $T_{\mathrm{pk}} \in [183, 195]\,^{\circ}$C,
$t_{\mathrm{h}} \in [0, 30]$~min, with the autoclave schedule a linear ramp at
$\dot r = 0.33\,^{\circ}$C\,min$^{-1}$ to the peak, a hold, and a symmetric ramp
down. The objective is available in closed form and every constraint requires a
solve, which is why solve count rather than iteration count is the natural cost
unit for the comparator of Section 3.7. At the 38~mm thickness used here the
reference cycle of 187.5\,$^{\circ}$C for 8~min runs about 17~h, and both the
degree-of-cure and peak-temperature constraints are simultaneously active
(Fig.~\ref{fig:testbed}).

\subsection{Surrogate architecture}

The surrogate is a physics-informed neural operator (PINO) in the sense of Li
et al.\ \cite{li2024pino}: a neural operator trained against the residual of the
governing equations together with supervised solution data. The backbone is the
Fourier neural operator (FNO) of Li et al.\ \cite{li2021fno}. The specific
architecture is not taken from a published model. It was built for this problem
from that backbone, the residual-mapping arrangement of the ResFNO of Chen et
al.\ \cite{chen2021}, and the two hard constraints described below, after
collocation-style architectures transferred from the composite-curing PINN
literature \cite{aminiNiaki2021} did not represent the internal exotherm at this
laminate thickness. Operator learning has been applied to composite cure
elsewhere \cite{gao2026,patel2025,humfeld2025}, in each case at fixed equation
form.

The model is a pair of networks, one for temperature and one for degree of cure,
each mapping an entire autoclave schedule $T_a(t)$ to an entire space-time field in a
single forward pass rather than querying $u(x,t)$ at scattered collocation
points. This matches the structure of the problem, which is a parametric family
of boundary conditions mapping to a family of solutions. Each network uses four
Fourier layers at width 64 followed by three fully connected output layers, and
the pair carries 8.5~M parameters, of which 8.4~M are spectral. Residuals of
\eqref{eq:heat} are evaluated by finite differences on the training grid,
first-order forward in time and second-order central in space, rather than by
automatic differentiation at scattered points. That choice removes the
double-backward cost of the collocation formulation, and it makes
residual-adaptive collocation sampling \cite{wu2023} inapplicable, since every
grid point is evaluated at every step.

Each Fourier layer applies a pointwise linear map and a spectral convolution
truncated to the lowest $N_m$ modes along the time axis,
\begin{equation}
\mathbf{v}_{l+1} = \sigma\!\Big( \mathbf{W} \mathbf{v}_l + \mathcal{F}^{-1}\big[\,\mathbf{R} \odot \mathcal{F}\mathbf{v}_l\,
\big] \Big), \quad \mathbf{R}_\kappa = 0 \;\;\text{for}\;\; |\kappa| > N_m .
\label{eq:fno}
\end{equation}
The truncation in \eqref{eq:fno} fixes a resolution limit independent of grid
sampling and training time: the finest feature the spectral path represents has
period $t_{\mathrm{cyc}}/N_m$. Representing a feature of width $w$ with at least
$n$ modes across it requires
\begin{equation}
N_m \;\gtrsim\; n\,\frac{t_{\mathrm{cyc}}}{w}.
\label{eq:modes}
\end{equation}
The ResFNO configuration uses $N_m = 16$ over a 222~min cycle. Over the
1023~min cycle here, 16 modes give a minimum representable period of 64~min,
longer than the 31.8~min (1908~s) full width at half maximum of the exotherm,
which therefore lies outside the representable set; neither longer training nor
a finer grid resolves it. Requiring $n = 4$ modes across the exotherm in
\eqref{eq:modes} gives $N_m \gtrsim 4 \times 61389 / 1908 \approx 128.7$, and
the nearest power of two, $N_m = 128$, is used.

Two properties are imposed by construction. First, the temperature network predicts a
correction to a low-pass reconstruction of the schedule, gated by an envelope
that vanishes at $t = 0$,
\begin{equation}
\hat T = T_0 + \big[T_F(t) - T_F(0)\big]
+ \big(1 - e^{-\gamma t / t_{\mathrm{cyc}}}\big)\, c(x,t),
\end{equation}
so $\hat T(x, 0) = T_0$ identically for any network output $c$. Second, the cure network
outputs per-node increments normalized by a softmax over the time axis and
accumulated exclusively,
\begin{equation}
\hat\alpha(x, t_j) = \alpha_\infty(x) \sum_{i < j} s_i(x),
\qquad s_i > 0, \;\; \textstyle\sum_i s_i = 1,
\end{equation}
so $\hat\alpha(x,0) = 0$ and $\hat\alpha$ is non-decreasing in $t$ with final
level $\alpha_\infty(x) \in (0,1)$. Both hold for any weights, trained or
untrained, so neither field carries an initial-condition loss term during training.

The training objective is the sum of the residual of \eqref{eq:heat}, a
supervised term against FEM fields, and a term restricted to the neighborhood
of the peak, added because the exotherm occupies about 3\,\% of the space-time
field while the peak-temperature constraint is determined entirely by it. Loss
terms are balanced by the adaptive weighting of Wang et al.\ \cite{wangS2021},
and residual points are weighted causally in time following Wang et al.\
\cite{wangS2022}.

Training cycles are drawn by a scrambled Sobol sequence over the design box. The
first $k$ points of such a sequence are themselves well distributed, so a
ten-cycle training set is a strict subset of a fifty-cycle one and differences
between them are attributable to sample count alone. The pretrained surrogate
from which the three warm-start strategies begin was trained on $n = 20$ cycles.
Each adaptation run, including cold start, trains on $n = 10$ cycles of the
revised physics and is validated on ten held-out cycles. Both sets are charged
to the adaptation run, ten FEM solves for training data and ten for
validation. The operator is trained on a $41\times1025$ grid, matching the FEM
node count in space and ten times coarser in time, and evaluated at the solver's
full 6~s resolution; the operator is resolution-invariant, so the training grid
controls cost and not achievable accuracy.

Before any revision, the converged surrogate meets every acceptance condition on
held-out cycles when trained on fifty, twenty or ten cycles, with worst-case
peak-temperature errors of 0.097, 0.27 and 0.58~K against the 5~K bound of
Section 3.3. Adding cycles beyond ten changes the outcome of no condition, which
places the data requirement for this problem at or below ten FEM solves. At
$n = 10$, data generation is 20 FES against 5{,}931 FES of training, or
0.3\,\% of total surrogate cost, so a physics revision costs the surrogate
training time and not data regeneration.

\subsection{Acceptance criterion}

A surrogate counts as usable when five conditions hold simultaneously, on the
worst case over every held-out cycle $c$ rather than on an average, and on two
consecutive evaluations rather than once:
\begin{equation}
\begin{aligned}
\max_c \|\hat T - T\|_2 / \|T\|_2 &\le 10^{-2},\\
\max_c \|\hat\alpha - \alpha\|_2 / \|\alpha\|_2 &\le 10^{-2},\\
\max_c \big| \hat T_{\max} - T_{\max} \big| &\le 5~\mathrm{K},\\
\max_c \big| \hat\alpha_{\min} - \alpha_{\min} \big| &\le 7\times10^{-3},\\
\mathbf{1}\{\hat g \le 0\} &= \mathbf{1}\{g \le 0\} \quad \forall c,
\end{aligned}
\label{eq:accept}
\end{equation}
where $g$ collects the three process constraints of \eqref{eq:opt} and
$\mathbf{1}\{\cdot\}$ is the feasibility verdict each model returns.

The first four conditions are continuous bounds on error and are satisfied by
reducing that error. The fifth is an equality between two indicator functions
and is discontinuous in the underlying fields. Where a constraint is active and
$g \approx 0$, an arbitrarily small field error changes
$\mathbf{1}\{\hat g \le 0\}$, so the fifth condition is independent of the other
four. Section 4.6 reports two cases in which they separate. The
peak-temperature threshold of 5~K is the engineering tolerance stated by Amini
Niaki et al.\ \cite{aminiNiaki2021}. Two consecutive confirming evaluations are
required so that a single favorable evaluation does not terminate training.

\subsection{Parameter and boundary-operator revisions}

Six revisions are applied to the converged surrogate (Table~\ref{tab:revisions}). Two scale the
activation energy $E_1$ of the first kinetics mechanism; two scale that
mechanism's reaction exponent $N_1$; one replaces the tool-side boundary
condition by the continuous Robin to Dirichlet interpolation of Eq.~\eqref{eq:blend} at
$d = 1$, referred to below as the tool-contact case; one
scales the convective coefficient $h$. The $E_1$ reductions match in direction
the effect of prepreg out-time on activation energy \cite{vo2012}, the change in
$h$ corresponds to a change of position in the autoclave \cite{bohne2018}, and
the tool-contact case to a change in tool-part thermal contact. No physical
event is assigned to the $N_1$ revisions.

Each revision is labeled three ways. The first is its \emph{tier}, which records
where in the equations the revision acts: a coefficient that scales a rate or a
flux ($E_1$, $h$), an exponent that reshapes the dependence of $k_1$ on $\alpha$
($N_1$), or the boundary operator. The coefficient and exponent tiers are both
parameter drift in the sense of Section 1, separated by the structural
difference described after Eq.~\eqref{eq:kin}; the boundary tier is an operator change.
The second is its
\emph{solution-field sensitivity}, computed before any adaptation run by solving
the perturbed and baseline systems at the reference cycle of Section 3.1
(187.5\,$^{\circ}$C, 8~min) and computing the
relative $L_2$ distance between the resulting degree-of-cure fields,
\begin{equation}
D = \frac{\big\|\alpha_{\mathrm{pert}} - \alpha_{\mathrm{ref}}\big\|_2}
{\big\|\alpha_{\mathrm{ref}}\big\|_2},
\label{eq:fieldD}
\end{equation}
summed over all saved snapshot times and all spatial nodes. The six values of
$D$ fall into three separated groups (Table~\ref{tab:revisions}): 0.15--0.23 (high), 0.11--0.13
(medium) and 0.03--0.04 (low). This quantity measures how far
a revision moves the solution and is independent of where the feasibility
boundary happens to lie. The third label is the physical pathway the revision
acts through, thermal or kinetics. Two magnitudes per sensitivity level allow
the second question of Section 1 to be asked within a level as well as across
levels.

Six revisions distributed over three-level groupings do not separate a grouping
from the revisions it contains. The exponent tier and the medium sensitivity
level consist of the same two $N_1$ cases, and the boundary tier consists of a
single case. Differences reported between tiers or sensitivity levels in
Section 4 are therefore differences between those particular revisions, and are
not established as general effects of the grouping.

The convective-coefficient case is applied at 1.6$\times$ rather than
0.4$\times$. At 0.4$\times$ the laminate cannot transfer the exotherm heat to the
surroundings: peak temperature reaches 274.9\,$^{\circ}$C against a
205\,$^{\circ}$C limit for every cycle in the design box, identical to five
significant figures, so no feasible cure cycle exists and the cost of
re-optimizing is undefined. The 1.6$\times$ end is the largest feasible
perturbation on that parameter.

\begin{table}[t]
\caption{Parameter and boundary-operator revisions. $D$ is the relative $L_2$
distance of \eqref{eq:fieldD} at the reference cycle, and the sensitivity level
groups the six values of $D$. Tier records where the revision acts; coefficient
and exponent revisions are parameter drift, and the boundary revision (the
tool-contact case) is an operator change.}\label{tab:revisions}
\centering\footnotesize
\begin{tabular}{@{}lllll@{}}
\toprule
Revision & Tier & $D$ & Sensitivity & Pathway \\
\midrule
$E_1 \times 0.976$ & coefficient & 0.148 & high   & kinetics \\
$E_1 \times 0.95$  & coefficient & 0.233 & high   & kinetics \\
$N_1 \times 0.75$  & exponent    & 0.111 & medium & kinetics \\
$N_1 \times 0.60$  & exponent    & 0.134 & medium & kinetics \\
Robin $\rightarrow$ Dirichlet & boundary & 0.045 & low & thermal \\
$h \times 1.6$     & coefficient & 0.029 & low    & thermal \\
\bottomrule
\end{tabular}
\end{table}

\subsection{Adaptation strategies}

Four strategies span the depth at which a surrogate can be repaired.
\emph{Cold start} discards the pretrained weights and trains from
initialization on the revised physics. \emph{Full fine-tune} begins from the
pretrained weights with every parameter trainable. \emph{Last-layer} freezes
everything but the output heads of the two networks, leaving 73{,}851
parameters (0.87\,\%) trainable. \emph{Low-rank adaptation} (LoRA) adds trainable
low-rank corrections at rank 4, with scaling 1 and Gaussian initialization at
$\sigma = 0.02$ \cite{wangY2025}.

The LoRA construction is described here because no published precedent applies
it to Fourier-operator spectral weights. Standard low-rank adapters are placed
on the convolutional lifting, local and projection paths, and the spectral
weights are additionally factorized per mode: for each retained mode $m$,
$\mathbf{W}_m \rightarrow \mathbf{W}_m + \mathbf{A}_m\mathbf{B}_m$. The spectral
weights account for roughly 8.4~M of the model's 8.5~M parameters. Adapting only
the convolutional paths would leave about 99\,\% of the model frozen and could
not alter the operator's spectral behavior, which is what a revised equation
changes; that configuration would duplicate last-layer adaptation in a weaker
form and the two strategies would be confounded. Per-mode factorization at rank 4
leaves about 12.5\,\% of the base model trainable.

All four strategies use a learning rate of $10^{-3}$ and the same plateau
schedule. A lower rate for the warm-start strategies is standard fine-tuning practice;
applying one only to them would compare three tuned strategies against an
untuned control, so the rate is held common. Rank is swept over $\{4, 16\}$ on
the high-sensitivity revisions; at rank 16 the adapters amount to 49.9\,\% of
the base model's parameters.

\subsection{Cost model}

All costs on both sides are expressed in FEM-equivalent solves (FES): for any
quantity with a wall-clock time $t$,
\begin{equation}
C[\,\cdot\,] = t[\,\cdot\,] \,/\, \mathrm{med}\,(t_{\mathrm{FEM}}),
\label{eq:fes}
\end{equation}
with $\mathrm{med}\,(t_{\mathrm{FEM}})$ the median time of one FEM forward solve
on the same machine. The normalization keeps a GPU-trained surrogate and a
CPU-bound solver comparable. The surrogate is charged for everything it
consumes,
\begin{equation}
C_{\mathrm{PINN}} = C_{\mathrm{train}} + (N_{\mathrm{train}} + N_{\mathrm{val}})\, C_{\mathrm{FEM}}
+ N_{\mathrm{eval}} C_{\mathrm{infer}}
\end{equation}
where data generation and validation against held-out cases are each paid in FEM
solves, and inference is measured rather than assumed free. The cost of one
repair, $C_{\mathrm{adapt}}$, applies this to an adaptation run: the training
wall-clock time up to the evaluation that confirms acceptance, excluding the
time spent in held-out evaluation, converted to FES, plus 20~FES for the ten
training and ten held-out FEM solutions of the revised physics. A censored run
is recorded at its total cost when the training cap expires, including the time
spent in held-out evaluation.

Consider an interval containing $N$ cure-cycle optimizations between one physics
revision and the next. The FEM route pays $N\,C_{\mathrm{FEM,opt}}$. The
surrogate route pays $C_{\mathrm{adapt}}$ once to repair the model, then
$N\,C_{\mathrm{PINN,opt}}$ to use it. Equating the two gives the break-even
reuse count, the number of optimizations per revision at which the surrogate
route becomes the cheaper of the two,
\begin{equation}
N^{*} = \frac{C_{\mathrm{adapt}}}
{C_{\mathrm{FEM,opt}} - C_{\mathrm{PINN,opt}}}
\label{eq:nstar}
\end{equation}
and the realized speedup over a finite interval of $N$ optimizations is
\begin{equation}
S(N) = \frac{N\,C_{\mathrm{FEM,opt}}}
{C_{\mathrm{adapt}} + N\,C_{\mathrm{PINN,opt}}}
\label{eq:sn}
\end{equation}
whose $N \rightarrow \infty$ asymptote,
$C_{\mathrm{FEM,opt}}/C_{\mathrm{PINN,opt}}$, is the quantity a
single-optimization speedup ratio reports.

Every FES figure is normalized by the FEM solve time measured on the machine
and in the run that produced it. Adaptation runs trained in single precision on
an NVIDIA T4 GPU (16~GB) in a Google Colab runtime, whose host CPU (Intel Xeon,
two virtual CPUs, about 13~GB of RAM) timed the FEM reference as the median of
seven solves at the start of every run: 1.18--1.60~s across the 130 runs,
median 1.24~s, one run above 1.38~s. Inference (Section 4.3) was timed on an
Apple M2 (eight cores, 8~GB unified memory) with PyTorch restricted to four CPU
threads, where the FEM solve is 0.80--0.88~s, using the fifty-cycle surrogate,
whose architecture and evaluation cost match the twenty-cycle model used for
adaptation. The FEM solver is single-threaded pure Python, without vectorized
numerical libraries, on both machines.

\subsection{FEM comparator}

The comparator is a gradient-based constrained optimization of the same
cure-cycle problem, solved by sequential least-squares quadratic programming
(SLSQP) over the design box with the analytic
objective of \eqref{eq:opt} and the three process constraints evaluated by FEM.
Every optimization starts from $(T_{\mathrm{pk}}, t_{\mathrm{h}}) =
(191\,^{\circ}\mathrm{C}, 15~\mathrm{min})$, an interior point that is not the
known optimum. Convergence tolerance is $10^{-4}$ with a forty-iteration cap.

Every FEM solve is charged, including those consumed by finite-difference
constraint gradients and one verification solve at the returned optimum.
Gradients are finite-difference. An adjoint obtains gradients at approximately
one extra solve regardless of design dimension, while finite differences cost
approximately one per design variable \cite{kennedy2010}, so at two design
variables the two differ by a factor of about two. Both the measured cost and
its adjoint projection are reported throughout. The SLSQP implementation used
(SciPy 1.13) does not cache constraint values between its value and gradient
calls, so each design point is solved at least once more than necessary; every such
repeated solve is charged, and the measured cost therefore overstates the cost
of a cached implementation (Table~\ref{tab:femcost}). The cost of the comparator is a count of
solves and does not depend on hardware.

\subsection{Statistical treatment}

Each of the six revisions is repaired by each of the four strategies across five
seeds, giving a 120-run primary grid, with a further ten runs for the rank
sweep. Training is capped at 1800~s of training time per run, a clock that
excludes held-out evaluation, and held-out evaluation occurs after every 60~s of
training time.

The cap makes the outcome a time-to-event measurement with right censoring. A
run that never meets \eqref{eq:accept} is a right-censored observation with a
known lower bound. Writing $d_i$ for the number of repairs completed at cost
$t_i$ and $n_i$ for the number of runs still unrepaired immediately before it,
cell cost is summarized by
\begin{equation}
\hat S(t) = \prod_{t_i \le t}\left(1 - \frac{d_i}{n_i}\right),
\qquad
\hat t_{1/2} = \inf\{\,t : \hat S(t) \le \tfrac12\,\},
\label{eq:km}
\end{equation}
so a censored run reduces $n_i$ for every later repair without producing a drop
of its own. Where $\hat S$ never reaches $\tfrac12$ within the budget,
$\hat t_{1/2}$ is undefined and only a lower bound is available; those cells
carry ``$>$'' in Table~\ref{tab:adapt}. Factor effects are tested by $k$-sample log-rank on
$\hat S$, and rank-ordering ability is summarized by Harrell's concordance index
using each level's $\hat t_{1/2}$ as the predicted cost, both pooled across
strategies and within each strategy. Confidence intervals
come from 2000 bootstrap replicates and are reported as undefined where fewer
than half the replicates yield a defined median. The acceptance criterion and
the training cap were fixed before the grid was run and were not adjusted when
cells failed. The four seed-0 runs on $E_1\times0.95$ were run before that
decision and were stopped against an earlier, stricter 1.6~K peak-temperature
bound. They are scored here against the 5~K bound from their validation
histories, which record the four field metrics at every evaluation. LoRA and
full fine-tune confirm at the same evaluations under either bound. Cold start
and last-layer, which did not meet the 1.6~K bound, confirm under the 5~K bound
at 782 and 1060~FES. The feasibility verdict was not logged for these two runs;
it agreed at acceptance in every other run on the two $E_1$ revisions.

\section{Results}

\begin{table}[t]
\caption{Cost of one cure-cycle optimization against FEM, as a count of forward
solves, every one charged. The starting point costs five solves (including one
at setup), each of the seven later iterates four (one evaluation, one uncached repeat, one
forward difference per design variable), plus one verification solve:
$5 + 7\times4 + 1 = 34$. On $h\times1.6$ a final step of
$7\times10^{-5}\,^{\circ}$C is evaluated once without a gradient,
$5 + 6\times4 + 1 + 1 = 31$. Without the repeats the costs would be 25 FES (23
on $h\times1.6$). The adjoint projection, two solves per iteration
plus verification, is the lower bound implied by \cite{kennedy2010}.}\label{tab:femcost}
\centering\footnotesize
\begin{tabular}{@{}lccc@{}}
\toprule
Revision & Iter. & FES & Adjoint \\
\midrule
none (baseline)               & 8 & 34 & 17 \\
$E_1 \times 0.976$            & 8 & 34 & 17 \\
$E_1 \times 0.95$             & 8 & 34 & 17 \\
$N_1 \times 0.75$             & 8 & 34 & 17 \\
$N_1 \times 0.60$             & 8 & 34 & 17 \\
Robin $\rightarrow$ Dirichlet & 8 & 34 & 17 \\
$h \times 1.6$                & 7 & 31 & 15 \\
\bottomrule
\end{tabular}
\end{table}

\begin{table*}[t]
\caption{Adaptation cost in FEM-equivalent solves, Kaplan--Meier median with
(crossings / runs). ``$>$'' marks a censored median: the survival curve never
reached 0.5, so the value is a lower bound given by the largest censoring time.
Each cost includes 20~FES for the training and held-out FEM solutions of the
revised physics. Two $E_1\times0.95$ runs are scored from their logged
histories (Section 3.8). Bold marks the cheapest strategy for each revision.}\label{tab:adapt}
\centering\footnotesize
\begin{tabular}{@{}lcccc@{}}
\toprule
Revision & Cold start & Full fine-tune & Last-layer & LoRA ($r{=}4$) \\
\midrule
$E_1 \times 0.976$            & 461 (5/5)      & 312 (5/5)          & 861 (5/5)          & \textbf{165 (5/5)} \\
$E_1 \times 0.95$             & 710 (5/5)      & 310 (5/5)          & 1038 (5/5)         & \textbf{207 (5/5)} \\
$N_1 \times 0.75$             & $>$1522 (0/5)  & $>$1492 (0/5)      & $>$1527 (0/5)      & $>$1494 (0/5) \\
$N_1 \times 0.60$             & $>$1533 (1/5)  & \textbf{412 (5/5)} & $>$1495 (0/5)      & $>$1490 (0/5) \\
Robin $\rightarrow$ Dirichlet & 1244 (3/5)     & 310 (5/5)          & \textbf{164 (5/5)} & 164 (5/5) \\
$h \times 1.6$                & $>$1517 (0/5)  & $>$1509 (0/5)      & \textbf{117 (5/5)} & 204 (5/5) \\
\bottomrule
\end{tabular}
\end{table*}

\begin{figure*}[t]
\centering
\includegraphics{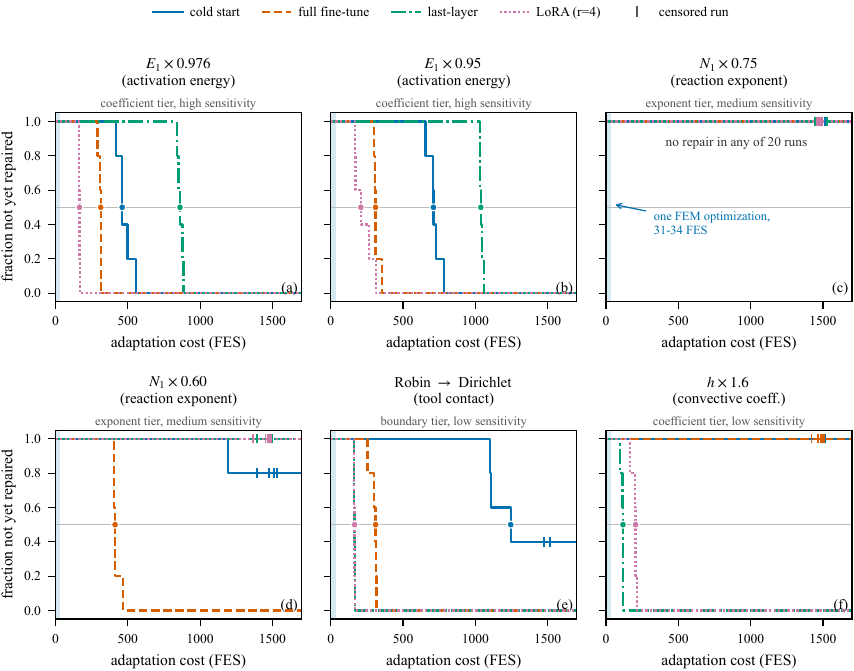}
\caption{Kaplan--Meier curves for the cost of repairing the surrogate, one panel
per revision. The vertical scale is the fraction of
the five seeds not yet repaired, so each step is one seed. Filled circles mark
the Kaplan--Meier median where it is defined; short vertical ticks mark
right-censored runs that exhausted the 1800~s training budget. The shaded strip at the
left of each panel is the cost of one cure-cycle optimization against FEM,
31--34 FES, the quantity the adaptation cost is compared against. In twenty-two
of twenty-four cells the curve reaches zero within the budget or does not descend
at all.}\label{fig:km}
\end{figure*}

\begin{figure*}[tb]
\centering
\includegraphics{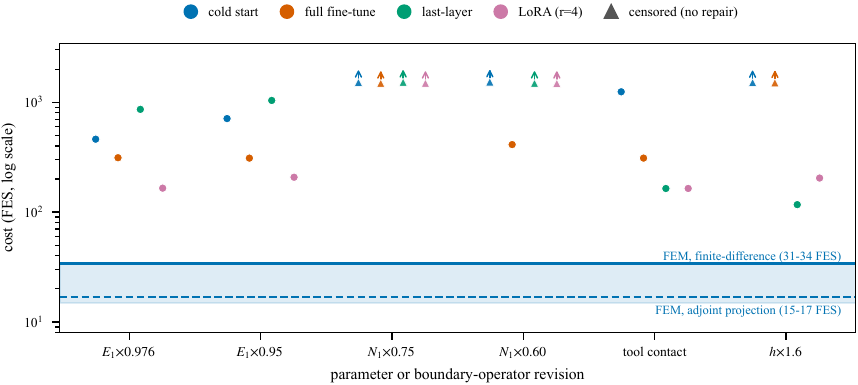}
\caption{Cost of one cure-cycle optimization against FEM (horizontal lines),
which does not change when the physics model is revised, against the
Kaplan--Meier median cost of repairing the surrogate after the same revision
(markers). Triangles with arrows mark cells where no repair was observed and the
value is a lower bound.}\label{fig:asym}
\end{figure*}

\subsection{Cost of the finite-element route under revision}

One cure-cycle optimization against FEM costs 31--34 FES across every revision
applied (Table~\ref{tab:femcost}), including the two for which no repair was found. SLSQP
converges in eight iterations in five of six cases and seven in the sixth. Under
the adjoint projection the same optimizations cost 15--17 FES. Gradient-based
optimization also locates a slightly better cycle than the brute-force scan used
to establish the design box, 1021.7 against 1023.2~min at baseline.

This value is the denominator in \eqref{eq:sn} and the reference against which
every adaptation cost below is read. A parameter or boundary-operator revision
changes the inputs the solver is given, and the solver is run again.

\subsection{Adaptation cost and all-or-nothing recovery}

Repairing the surrogate after the same revisions costs between 117 FES and more
than 1{,}533 FES censored (Table~\ref{tab:adapt}, Fig.~\ref{fig:km}). Against 31--34 FES on the FEM side,
a revision costs the solver no additional compute
and costs the
surrogate between one and two orders of magnitude more, each time it occurs
(Fig.~\ref{fig:asym}).

Bootstrap confidence intervals are tight wherever a median is defined, for
example 165 [164, 167] FES for LoRA and 312 [290, 316] for full fine-tune on
$E_1\times0.976$, and 117 [95, 118] for last-layer on $h\times1.6$; cold start
on the tool-contact case, 1244 [1102, 1244], is borderline, with 33\,\% of
replicates yielding no defined median.

Table~\ref{tab:adapt} addresses whether cost varies in steps or along a smooth curve.
Twenty-two of the twenty-four revision-strategy cells are 0/5 or 5/5: a strategy
repairs a given revision in every seed or in none. Successful repairs
concentrate at low cost, 54 of the 74 crossings falling below 500 FES with a
median of 310, while censored runs fall between 1368 and 1533 FES having
exhausted the budget. The two populations are separated by a gap. Cost varies in
steps, but the step separates (revision, strategy) pairs rather than the
categories of revision named in the third question of Section 1.

One revision was repaired by no strategy. On $N_1\times0.75$, twenty runs across
four strategies and five seeds produced zero recoveries. Within the budget
allowed, no repair was found.

The consequence of the step structure is that selecting an adaptation strategy
unsuited to the revision costs the repair itself, and the additional time spent
is bounded by the training cap.

\subsection{Break-even reuse count and realized speedup}

One surrogate evaluation, comprising schedule construction, both network passes
over the full $1025\times41$ grid, and reduction to the constrained quantities,
costs 0.0360 FES in double precision and 0.0199 FES in single, against an FEM
forward solve of 0.80--0.88~s on the same machine. One surrogate-driven optimization therefore costs
0.68--1.22 FES against the comparator's 34, counting the same 34 evaluations.
Charging inference raises every break-even count by about 4\,\% in double
precision and 2\,\% in single: in double precision, LoRA on $E_1\times0.976$
moves from 4.9 to 5.0 re-optimizations and last-layer on $h\times1.6$ from 3.4
to 3.6. Table~\ref{tab:breakeven} and every break-even count below use double precision and the
baseline $C_{\mathrm{FEM,opt}} = 34$ for every revision.

\begin{figure}[t]
\centering
\includegraphics{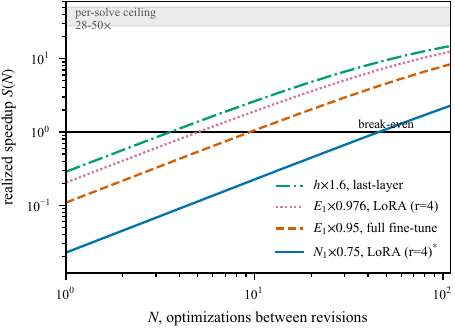}
\caption{Realized speedup $S(N)$ over an interval of $N$ optimizations between
successive revisions, for four representative cells. $S<1$ means the FEM route
is cheaper. Every cell begins below break-even; the asterisked curve is a bound
computed from the LoRA censoring time, since no repair was observed on that
revision. The shaded band is the per-solve asymptote on this testbed,
28--50$\times$, which is the quantity a single-optimization speedup ratio
reports.}\label{fig:speedup}
\end{figure}

Break-even ranges from 3.6 to more than 45 re-optimizations per revision
(Table~\ref{tab:breakeven}, Fig.~\ref{fig:speedup}). At a single re-optimization every cell in the grid is slower than
FEM, the best reaching $S=0.29$. Twenty-three of twenty-four cells are still
below break-even at $N=5$. The best cell reaches 14.2$\times$ at $N=100$.

The answer to the first question of Section 1 therefore depends on how often
the physics model is revised, which this study does not measure; the
transferable result is the break-even count, to be set against an
independently estimated revision cadence.

The break-even count also depends on the cost of one forward solve, through
\eqref{eq:fes}. On a solver $k$ times more expensive, the training part of
$C_{\mathrm{adapt}}$ is a fixed wall-clock time and falls to $1/k$ in FES, as
does $C_{\mathrm{PINN,opt}}$, while the $C_{\mathrm{data}} = 20$~FES of
training and held-out FEM solutions and the 34 solves of
$C_{\mathrm{FEM,opt}}$ are counts of solves and do not change. Hence
\begin{equation}
N^{*}(k) = \frac{(C_{\mathrm{adapt}} - C_{\mathrm{data}})/k + C_{\mathrm{data}}}
{C_{\mathrm{FEM,opt}} - C_{\mathrm{PINN,opt}}/k},
\label{eq:nstark}
\end{equation}
which equals \eqref{eq:nstar} at $k=1$ and approaches
$C_{\mathrm{data}}/C_{\mathrm{FEM,opt}} = 0.59$ as $k$ grows, for every
revision and strategy. One re-optimization repays adaptation once $k$ exceeds
$k_1$ (Table~\ref{tab:breakeven}), 7.0 to 28.1 with the cheapest strategy for each repaired
revision; on $N_1\times0.75$ no repair was found, at any $k$.

The asymptote of $S(N)$ on this testbed is 28--50$\times$, for single
unbatched evaluations in double and single precision, rather than
500$\times$. A per-solve speedup ratio measures the expense of the baseline
solve as much as the quality of the surrogate: W\"urth et al.'s FEM solve takes
2.43~h and the solve here takes 0.8~s. Two studies can report ratios differing
by an order of magnitude while describing surrogates of equivalent accuracy,
which makes break-even counts the more portable quantity.

\begin{table}[t]
\caption{Break-even reuse count and realized speedup, computed with
$C_{\mathrm{FEM,opt}} = 34$ and $C_{\mathrm{PINN,opt}} = 1.22$~FES (double
precision). $S<1$ means the FEM route is cheaper. $k_1$ is the solve-cost
multiple at which \eqref{eq:nstark} reaches one re-optimization. Entries for
$N_1\times0.75$ are bounds, since no repair was observed; they use the smallest
of the four censoring bounds, full fine-tune at 1492~FES.}\label{tab:breakeven}
\centering\footnotesize
\begin{tabular}{@{}lrrrrrr@{}}
\toprule
Revision / strategy & $N^{*}$ & $S(1)$ & $S(5)$ & $S(25)$ & $S(100)$ & $k_1$ \\
\midrule
$E_1\times0.976$ / LoRA   & 5.0    & 0.20 & 0.99 & 4.35 & 11.83 & 10.4 \\
$E_1\times0.95$ / full    & 9.5    & 0.11 & 0.54 & 2.50 & 7.86 & 20.8 \\
$h\times1.6$ / last-layer & 3.6    & 0.29 & 1.38 & 5.76 & 14.20 & 7.0 \\
tool contact / last-layer & 5.0    & 0.21 & 1.00 & 4.37 & 11.87 & 10.4 \\
$N_1\times0.75$ / all     & $>$45.5 & 0.02 & 0.11 & 0.56 & 2.11 & $>$105 \\
\bottomrule
\end{tabular}
\end{table}

\subsection{Candidate predictors of adaptation cost}

Three candidate orderings of cost are examined: the magnitude of the
perturbation, solution-field sensitivity and tier.

\emph{Magnitude does not order cost.} $N_1\times0.60$ is a strictly larger
perturbation of the same coefficient than $N_1\times0.75$, and full fine-tune
repairs it in all five seeds at 412 FES while failing in all five seeds on the
smaller one. The effect holds in every seed.

\emph{Solution-field sensitivity orders the cases in reverse.} The sensitivity
levels of \eqref{eq:fieldD} separate the revisions significantly (Table~\ref{tab:factors}), and
the ordering runs backwards: crossing rates are 40/40 for high, 6/40 for medium
and 28/40 for low, so the level whose fields move furthest is the one
adapted most easily. Pathway, the remaining label, is the weakest of the four
factors in Table~\ref{tab:factors}.

\emph{Tier ordering agrees with cost on this testbed}: exponent (6/40
crossings), then coefficient (50/60), then boundary (18/20). As noted in
Section 3.4, the exponent tier consists of the two $N_1$ cases and the boundary
tier of one case, so this ordering describes those revisions and is not yet a
general tier-level effect.

The concordance values quantify how much of each grouping's apparent effect is
the identity of the cases it contains: per strategy, knowing which revision occurred reaches
$C = 0.86$--$0.95$, while the best coarse grouping reaches $C = 0.71$--$0.89$.
Knowing the category is less informative than knowing the case, in every
strategy. Separating the two requires roughly four distinct revisions per level.

\begin{table}[t]
\caption{Factor models. $C$ is Harrell's concordance index, computed with each
level's Kaplan--Meier median as the predicted cost, pooled across the four
strategies; the per-strategy values of Section 4.4 condition on strategy and
are higher. $C$ is capped by level count, so each factor should be read against
revision identity.}\label{tab:factors}
\centering\footnotesize
\begin{tabular}{@{}lrrrr@{}}
\toprule
Factor & Levels & $\chi^2$ & $p$ & $C$ \\
\midrule
Solution-field sensitivity & 3 & 53.63 & $2.3\times10^{-12}$ & 0.713 \\
Tier                       & 3 & 54.19 & $1.7\times10^{-12}$ & 0.724 \\
Pathway                    & 2 & 6.89  & $8.6\times10^{-3}$  & 0.598 \\
Revision identity          & 6 & 66.08 & $6.7\times10^{-13}$ & 0.716 \\
\bottomrule
\end{tabular}
\end{table}

\subsection{Effects of trainable capacity and adaptation strategy}

The ordering expected from trainable capacity inverts. On the high-sensitivity
revisions, LoRA, with 12.5\,\% of parameters trainable, is the least expensive
strategy at 165 and 207 FES, and all four strategies succeed. On the low-sensitivity
$h\times1.6$, both full-capacity strategies fail in all ten runs while both
parameter-efficient strategies succeed in all ten, with last-layer at 117 FES
the cheapest cell in the grid. Increasing trainable capacity does not make the
difficult cases repairable.

No strategy is best on every revision. Aggregate crossing counts are close, full
fine-tune 20/30, LoRA 20/30, last-layer 20/30, cold start 14/30, while the
ordering between strategies reverses across revisions. Last-layer is
simultaneously the worst strategy on the high-sensitivity revisions, at 1038 FES, and
the cheapest cell in the grid. The finding from the transfer-learning
literature that last-layer fine-tuning underperforms concerns MLP-style PINNs,
which have no feature hierarchy, while a Fourier neural operator does
\cite{wangY2025}. Cold start is never the cheapest
option on any revision.

A rank sweep found no effect of LoRA capacity: $r=4$ and $r=16$, which train
12.5\,\% and 49.9\,\% of the base model's parameter count, are
indistinguishable on both kinetics revisions, 165 against 165 FES on
$E_1\times0.976$ and 207 against 212 on $E_1\times0.95$.

\subsection{Failure modes of the unrepaired revisions}

The two reaction-exponent cases fail differently from the other censored cells,
and the distinction matters for the interpretation of Section 4.4.

On $N_1\times0.75$, the LoRA run with seed 4 finishes 7 to 18 times better than
the acceptance criterion on every field metric: relative $L_2$ of
$5.8\times10^{-4}$ in temperature against a bound of 0.01, $1.5\times10^{-3}$ in
degree of cure, a peak-temperature error of 0.34~K against a 5~K bound, and a
minimum-degree-of-cure error of $3.9\times10^{-4}$ against 0.007. None of its 29
evaluations satisfies the criterion, because it and the solver return different
feasibility verdicts for the same held-out cycles, the fifth condition of
\eqref{eq:accept}. Cold start and full fine-tune on $h\times1.6$ fail
differently: relative $L_2$ in degree of cure stalls at 0.011--0.013 against the
0.01 bound, still descending when the budget expires.

Two failure modes therefore share one censoring label, and field accuracy does
not distinguish them. Training failures in physics-informed models are commonly
optimization failures rather than representational ones \cite{krishnapriyan2021};
only the second of these two cases has that character. At the reference cycle
the minimum degree of cure exceeds its 0.9 limit by $4.2\times10^{-4}$
(Fig.~\ref{fig:testbed}c), the same order as the surrogate's own error in that quantity, which
is consistent with proximity to an active constraint producing an unstable
binary verdict at arbitrary field accuracy. This mechanism is inferred from two
of the thirty-four censored reaction-exponent runs, the LoRA runs with seed 4 on
$N_1\times0.75$ and $N_1\times0.60$; the remaining thirty-two were not
re-scored. Distinguishing constraint proximity from a systematic bias
in the predicted minimum degree of cure requires re-scoring the saved weights
with the feasibility verdict recorded, which is left to future work.

\section{Discussion}

\subsection{One-time versus recurring cost}

\looseness=-1
Every amortization axis in the literature examined here holds the physics fixed.
W\"urth et al.\ amortize over changes to the objective \cite{wurth2023}; Xue et
al.\ over the design-variable distribution \cite{xue2020}; Winkler and Stoll
over queries \cite{winkler2026}; Zhang et al.\ over forward solves within one
PDE family \cite{zhang2026}. All four are one-time investments, and a surrogate
requiring ten thousand uses to repay its construction can accumulate them over a
long period of use at fixed physics.

\looseness=-1
Adaptation cost accrues differently. It is paid again at every revision, so the
relevant question is whether the surrogate repays its adaptation before the next
revision arrives. A per-revision break-even of five is binding when the kinetics
model is revised every third optimization and immaterial when it is revised
every hundredth, although the arithmetic is the same in both cases.

\subsection{Applying the break-even count}

\looseness=-1
Table~\ref{tab:adapt} with Eq.~\eqref{eq:nstar} gives, for each revision and each adaptation
strategy, the number of re-optimizations at which the surrogate route becomes
cheaper, and, because Section 4.2 shows the cost surface is close to binary,
whether it becomes cheaper at all; Table~\ref{tab:breakeven} lists representative cells. Both
outcomes appear in the data: LoRA
on the two $E_1$ revisions repays at $N^{*} = 5.0$ and 6.3, and
$N_1\times0.75$ does not repay under any strategy tested. Comparing those counts
against an estimate of how often the physics model is revised gives the
answer for a particular case.

\looseness=-1
For a process whose FEM solve is more expensive than the one used here,
\eqref{eq:nstark} with the $k_1$ column of Table~\ref{tab:breakeven} gives the corresponding
count. The values of $N^{*}$ in Table~\ref{tab:breakeven} are therefore properties of a 0.8~s
solve as much as of the revisions, while the within-column comparisons of
Sections 4.2, 4.4 and 4.5 are independent of solve cost. Design dimension is a
further factor: two variables is small, and FEM's finite-difference gradient
cost grows with dimension while an adjoint's does not.

\subsection{Implications for drift benchmarking}

\looseness=-1
Section 4.4 has a direct consequence for benchmark design. Severity along a
scalar axis, the parameterization used by the nearest existing benchmark
\cite{setinek2026}, does not measure what determines adaptation cost, and on
this testbed it orders cost backwards; the identity of the individual revision
is the strongest predictor. Benchmarks should therefore report cost per
mechanism rather than per severity level, carry at least four distinct revisions
per taxonomy level so that category and case are separable, and report
adaptation cost under censoring rather than accuracy at a fixed budget. A
fixed-budget accuracy number does not distinguish a repair that is expensive
from a repair that was not found, and that distinction is the largest effect
measured here.

\section{Limitations}

\looseness=-1
\emph{Testbed scope.} The results come from one one-dimensional testbed with two
design variables and a 0.8~s solve. Break-even counts fall with solve cost as
given by \eqref{eq:nstark}, so the values of $N^{*}$ reported here are
specific to this problem. The step structure, the failure of magnitude and
sensitivity level to order cost, and the inversion of the capacity ordering are
within-column comparisons and are independent of solve cost. The material system
is a thermoset epoxy; matrix systems whose processing physics differ in form,
such as thermoplastic composites, are not represented. The six
revisions are parameter drift and one operator change; equation-form change,
which two earlier studies identify as untested
\cite{aminiNiaki2021,jeong2024}, is not tested here either.

\looseness=-1
\emph{Comparator fidelity.} The comparator uses finite-difference gradients and
uncached constraint evaluations (Section 3.7, Table~\ref{tab:femcost}). The engineering time
required to build and maintain a retraining pipeline is not measured.

\section{Conclusions}

This study measures what parameter and boundary-operator revisions cost a
physics-informed surrogate against a full FEM optimization and how the
resulting break-even count scales with solve cost, shows that neither
perturbation magnitude nor solution-field sensitivity orders that cost, and
shows that the cost varies in steps between revision-strategy pairs.

\looseness=-1
Adapting the surrogate to one revision costs 117 to more than 1{,}533 FES,
against 31--34 FES for one full FEM optimization, and on the 0.8~s solve used
here the surrogate becomes the cheaper route after 3.6 to more than 45
re-optimizations per revision. Training time does not grow with solve cost
while the comparator's 34 solves do, so that count falls to one once a solve
costs 7 to 28 times more, with the cheapest strategy for each repaired
revision, and approaches a floor of 0.59 set by the twenty FEM solves of
training and validation data.

\looseness=-1
Within this six-revision testbed, the cost in FES of a revision was not ordered
by the magnitude of the perturbation, by how far the solution fields moved, or
by whether the perturbation was kinetic or thermal. Adaptation difficulty was
more strongly associated with the identity and structural location of the
particular revision. Changes to the exponent $N_1$ were not repaired in
85\,\% of runs, while every run on the activation energy $E_1$ was
repaired. The observed difficulty of the $N_1$ cases should not
yet be interpreted as a general tier-level effect.

\looseness=-1
Additionally, the variation in cost closely resembles steps instead of a curve.
Twenty-two of the twenty-four revision-strategy combinations succeed in every seed
or fail in every seed, with successful repairs typically below 500 FES and
unsuccessful ones failing to converge at all.

\looseness=-1
The surrogate tested here learns from a physics residual and supervised FEM
data together; future work should test a formulation trained on the residual
alone, extend the testbed to three-dimensional parts, whose more expensive
solves \eqref{eq:nstark} predicts will lower the break-even count, and validate
against physical cure trials.

\end{document}